\documentclass[sigconf,nonacm]{aamas} 

\usepackage{balance} 
\usepackage{amsmath} 
\usepackage{algorithm} 
\usepackage{algpseudocode}
\usepackage{tikz} 
\usetikzlibrary{arrows.meta}

\setcopyright{none}
\acmConference[AAMAS 2027]{AAMAS 2027}{May 3--7, 2027}{Hanoi, Vietnam}

\title[Goal Recognition in Incomplete Domains]{Goal Recognition in Incomplete Domain Models: Rationality as Model Evidence}

\author{Chenyuan Zhang}
\affiliation{\institution{Monash University}\city{Melbourne}\country{Australia}}

\begin{abstract}
Goal recognition aims to infer an actor's intended goal from a sequence of
observed actions. Existing approaches commonly assume a complete domain model,
whereas in many real-world scenarios an observer has only partial knowledge of
the environment and action dynamics. We address this setting by using the
observations to reason jointly about the actor's goal and the possible
completions of the incomplete domain model. They impose hard constraints that
rule out inconsistent completions, and they favor completions under which the
observed behavior is rational and goal-directed. Following this view,
we develop an efficient landmark-based recognizer that samples completions and
needs no planner, and Posterior-Guided Completion Search (PGCS), a
planning-based recognizer that weights completions with a plan-cost likelihood
and searches for those that best explain the observations. Experiments on the incomplete-domain benchmark from prior work
show that both recognizers improve on the established
landmark-based method by a margin that is larger for more incomplete domain
models. The landmark-based
recognizer is the efficient choice, whereas PGCS achieves
the highest F1 when the time budget allows.
Ablations show that completion sampling, the hard
constraints, the plan-cost likelihood and the posterior-guided search all
contribute to the performance improvement.
\end{abstract}


\newcommand{\BibTeX}{\rm B\kern-.05em{\sc i\kern-.025em b}\kern-.08em\TeX}

\begin{document}




\maketitle 
\begin{center}\small Accepted to AAMAS 2027. Author preprint.\end{center}



\section{Introduction}
\label{sec:introduction}

Consider a household robot that observes a person in a kitchen and must infer
whether the person's goal is to make tea, which requires a cup from the
cupboard, or to mop the floor, which requires the mop from the closet. The robot's
knowledge of the kitchen is incomplete. In particular, it does not know whether
the cupboard's child lock must be released before a cup can be taken. The robot then observes
the person release the lock. Whether this release action is evidence
for the tea goal depends on exactly what the robot does not know. To interpret the observation, the robot must reason jointly about the person's
goal and whether the lock blocks the cupboard.

Such situations are common in multi-agent settings, where an agent must infer
other agents' goals although complete models of the environment and of those
agents' capabilities are often
unavailable~\cite{zhuo2013refining,pereira2019landmarkenhanced}. We model this
setting as goal recognition in an incomplete domain. Goal
recognition infers which of several candidate goals an actor pursues from an
observation sequence of its actions. Most existing recognizers assume that the
observer knows the model in which the actor
acts~\cite{ramirez2010probabilistic, pereira2020landmarkbased}. In contrast, in
an incomplete domain~\cite{nguyen2017robust}, the observer has access only to an incomplete
STRIPS model that marks some
preconditions and effects of its actions as \emph{possible}. In the example, the cupboard being unlocked is a
possible precondition of taking a cup. Deciding for each possible precondition
and effect whether it holds gives one complete STRIPS model, which we call a
\emph{completion}. The kitchen model has two completions, one in which taking a
cup requires the lock to be released and one in which it does not. The actor acts in
one completion, and the observer does not know which one. 

The only prior approach to goal recognition in this setting
is that of Pereira et al.~\cite{pereira2018goalrecognition,pereira2019landmarkenhanced}.
Their recognizer relies on
landmarks (i.e., facts that every plan for a goal must achieve~\cite{hoffmann2004ordered}).
It extracts landmarks from an optimistic relaxed planning graph that ignores
possible preconditions and assumes that possible add effects occur. In the example, the optimistic graph drops the lock
precondition, so it misses that the cupboard being unlocked is a landmark of the tea
goal if the true completion has the lock precondition. Their recognizer therefore gains no information from the
observed release action. 

More fundamentally, their approach
reasons over a single optimistic graph rather than over individual completions. Yet the actor produces the observations in its true completion, so they carry
evidence about which completion that is. Therefore, a recognizer that reasons over
individual completions can use this evidence to concentrate on the completions
that best explain the behavior. This
evidence takes two forms. First, the observations impose hard constraints, ruling out any completion in which some observed action could not have been executed. In the example, observing the person
take a cup without releasing the lock would rule out the completion in which
the lock blocks the cupboard. The release action is executable in both completions, so hard constraints cannot separate them here.
Rationality provides a second form of evidence that does separate them. If the
lock does not block the cupboard, the release action is a wasted step for
both goals, which a rational actor would not take. If it does, the release
action is a necessary step toward the tea goal, so rationality
shifts weight toward this completion. Under this completion, the release action is in turn evidence for the tea goal.

In this work, we develop two recognizers that exploit this evidence.
Our contributions are as follows:
\begin{itemize}
  \item We take a Bayesian view of goal recognition in incomplete domains that
  marginalizes over completions, and instantiate it with the landmarks of
  individual completions. Evaluating them on sampled completions that satisfy the hard
  constraints yields landmark sampling, an efficient recognizer that needs no
  planner.
  \item Because landmarks cannot penalize wasted steps, we propose
  Posterior-Guided Completion Search (PGCS), an algorithm that uses a plan-cost
  likelihood to weight each completion by how rationally it explains the
  observations and a posterior-guided search to find the completions that best
  explain them.
  \item Experiments on the incomplete-domain benchmark of prior
  work~\cite{pereira2019landmarkenhanced} and a gap-free variant show that both
  recognizers improve F1 over the established landmark-based method, with gains
  that are larger for more incomplete models. Ablations show that completion
  sampling, the hard constraints, the plan-cost likelihood and the
  posterior-guided search each contribute to these gains.
\end{itemize}

\section{Problem Formulation}
\label{sec:formulation}

We adopt the problem setting of Pereira et al.~\cite{pereira2018goalrecognition, pereira2019landmarkenhanced}, which is summarized below.

\subsection{Incomplete STRIPS Model}
\label{sec:environment-model}

A complete model
$M=\langle F,A\rangle$ consists of a set of facts $F$ and a set of actions $A$,
where each action has preconditions, add effects, and delete effects. Following
Nguyen et al.~\cite{nguyen2017robust}, an incomplete model
$\widetilde M=\langle F,\widetilde A\rangle$ augments each action with
possible preconditions and effects. An incomplete
action $\widetilde a\in\widetilde A$ is a six-tuple
\begin{equation}
  \begin{aligned}
  \widetilde a = \langle{}
    &\mathit{pre}(\widetilde a),
     \widetilde{\mathit{pre}}(\widetilde a), \\
    &\mathit{eff}^{+}(\widetilde a),
     \mathit{eff}^{-}(\widetilde a), \\
    &\widetilde{\mathit{eff}}^{+}(\widetilde a),
     \widetilde{\mathit{eff}}^{-}(\widetilde a)\rangle,
  \end{aligned}
  \label{eq:incomplete-action}
\end{equation}
where the untilded sets are known preconditions and effects, while
$\widetilde{\mathit{pre}}(\widetilde a)$,
$\widetilde{\mathit{eff}}^{+}(\widetilde a)$, and
$\widetilde{\mathit{eff}}^{-}(\widetilde a)$ contain possible preconditions,
add effects, and delete effects, respectively.
Each fact occurrence in these possible sets is an
\emph{annotation}.
A \emph{completion} fixes each annotation as present or absent, yielding a
complete model. We denote the resulting completion space by
$\mathcal C(\widetilde M)$. The number of completions is $2^K$ where $K=\sum_{\widetilde a\in\widetilde A}|\widetilde{\mathit{pre}}(\widetilde a)| + |\widetilde{\mathit{eff}}^{+}(\widetilde a)| + |\widetilde{\mathit{eff}}^{-}(\widetilde a)|$ is the number of annotations.

\subsection{Goal Recognition in Incomplete Domain Models}
\label{sec:problem-formulation}
A goal-recognition problem over an incomplete domain is a tuple
\begin{equation}
  \widetilde T
  = \langle \widetilde M,I,\mathcal G,\mathit{Obs}\rangle,
  \label{eq:incomplete-gr-problem}
\end{equation}
where $I\subseteq F$ is the initial state, $\mathcal G$ is a finite set of
candidate goals $G\subseteq F$, and
$\mathit{Obs}=\langle o_1,\ldots,o_m\rangle$ is an order-preserving subsequence
of a plan executed by the actor. The actor acts in exactly one completion
$C^*\in\mathcal C(\widetilde M)$, and the plan achieves the
actor's intended goal $G^*\in\mathcal G$ under the true completion $C^*$. The observer does not know $C^*$ and sees only the names of
the observed actions without their exact effects. Given only $\widetilde T$, its
task is to infer $G^*$.

Pereira et al.~\cite{pereira2018goalrecognition,
pereira2019landmarkenhanced} return a set of recognized goals
$\widehat{\mathcal G}\subseteq\mathcal G$. We instead infer a posterior
$\Pr(G\mid\mathit{Obs})$ over the candidate goals. Conditioning on the other components of $\widetilde T$
is left implicit throughout.
To compare with prior work, we return
the goals whose posterior is within $\tau$ of the maximum,
\begin{equation}
  \widehat{\mathcal G}_{\tau}
  = \left\{
      G\in\mathcal G
      \;\middle|\;
      \Pr(G\mid\mathit{Obs}) \geq p^*-\tau
    \right\},
  \label{eq:recognized-goal-set}
\end{equation}
where $p^*=\max_{G'\in\mathcal G}\Pr(G'\mid\mathit{Obs})$ and $\tau\geq 0$ is
the recognition threshold, which plays the role of the threshold of Pereira et
al.~\cite{pereira2020landmarkbased}. We set $\tau=0$ in this work, which returns all goals that
maximize the posterior. By default, the priors over candidate goals and
completions are uniform.


\section{A Bayesian View of Landmark-Based Goal Recognition}
\label{sec:revise}

We first review the landmark-based approach of Pereira et
al.~\cite{pereira2018goalrecognition,pereira2019landmarkenhanced}. To the best of our knowledge, this is the only prior goal-recognition method for incomplete STRIPS
domain models. We then recast goal recognition under incomplete domain models
from a Bayesian perspective, and refine landmark semantics over individual
completions so that landmarks supply the likelihood the Bayesian formulation needs.

\subsection{Landmark-Based Goal Recognition in Incomplete Domains}
\label{sec:landmark-incomplete}

A fact landmark for a goal $G$ is a fact that must hold at some point in every
plan that reaches $G$ from the initial state~\cite{hoffmann2004ordered}.
Landmark-based goal recognition extracts landmarks for each candidate goal and
uses the observations to determine which landmarks have been achieved. A goal
whose landmarks receive greater observational support is ranked higher. This provides an efficient alternative to invoking a planner
separately for every candidate goal~\cite{pereira2020landmarkbased}.

Pereira et al.~\cite{pereira2019landmarkenhanced,pereira2020thesis} adapt
landmark extraction to an incomplete model by constructing an
\emph{Optimistic Relaxed Planning Graph} (ORPG), a layered directed graph that
alternates between fact and action layers. The initial state forms the first
fact layer. An edge from a fact to an action represents a known precondition,
whereas an edge from an action to a fact represents a known or possible add
effect. At each level, actions whose known preconditions are present are added,
and their add effects are propagated to the next fact layer; this process
continues until no new facts are reached. In summary, the ORPG combines an optimistic
treatment of incomplete annotations with standard delete relaxation: actions
need not satisfy possible preconditions, possible add effects are assumed to
occur, and delete effects are ignored so reached facts never become false.

We use the following example, adapted from the style of Pereira et
al.~\cite{pereira2019landmarkenhanced}, throughout this section.

\begin{example}[Running incomplete domain]
\label{ex:running-incomplete-domain}
Let $F=\{q,z,x,y,r,g\}$,
$\widetilde A=\{u,v,d_x,d_y,a,b,c\}$, $I=\emptyset$, $G=\{g\}$, and
$\mathit{Obs}=\langle d_x\rangle$. Using the incomplete-action representation
in Eq.~\eqref{eq:incomplete-action}, every $\widetilde a\in\widetilde A$ satisfies
$\widetilde{\mathit{pre}}(\widetilde a)=\mathit{eff}^{-}(\widetilde a)=
\widetilde{\mathit{eff}}^{-}(\widetilde a)=\emptyset$. The remaining components are
\begin{equation*}
  \begin{array}{c|c|c|c}
    \widetilde a & \mathit{pre}(\widetilde a) & \mathit{eff}^{+}(\widetilde a)
      & \widetilde{\mathit{eff}}^{+}(\widetilde a) \\ \hline
    u   & \emptyset & \{q\} & \emptyset \\
    v   & \emptyset & \{z\} & \emptyset \\
    d_x & \{q,z\}   & \{x\} & \emptyset \\
    d_y & \{q,z\}   & \{y\} & \emptyset \\
    a   & \{x\}     & \{r\} & \emptyset \\
    b   & \{q,y\}   & \emptyset & \{r\} \\
    c   & \{r\}     & \{g\} & \emptyset
  \end{array}
\end{equation*}
The only possible annotation is
$r\in\widetilde{\mathit{eff}}^{+}(b)$, so the incomplete model has two
completions.
\end{example}

\begin{figure*}[t]
  \centering
  \begin{tikzpicture}[
      x=1.35cm,
      y=0.9cm,
      >=Latex,
      fact/.style={circle,draw,minimum size=6mm,inner sep=1pt},
      action/.style={rectangle,draw,rounded corners=1pt,
        minimum width=7mm,minimum height=5mm,inner sep=1.5pt},
      known/.style={->,semithick},
      possible/.style={->,semithick,dashed},
      layer/.style={font=\scriptsize}
    ]
    \node[layer] at (0,1.65) {$F_0$};
    \node[layer] at (1,1.65) {$A_0$};
    \node[layer] at (2,1.65) {$F_1$};
    \node[layer] at (3.2,1.65) {$A_1$};
    \node[layer] at (4.4,1.65) {$F_2$};
    \node[layer] at (5.6,1.65) {$A_2$};
    \node[layer] at (6.8,1.65) {$F_3$};
    \node[layer] at (8,1.65) {$A_3$};
    \node[layer] at (9.2,1.65) {$F_4$};

    \node[fact] (init) at (0,0) {$\emptyset$};
    \node[action] (u) at (1,0.75) {$u$};
    \node[action] (v) at (1,-0.75) {$v$};
    \node[fact] (q) at (2,0.75) {$q$};
    \node[fact] (z) at (2,-0.75) {$z$};
    \node[action] (dx) at (3.2,0.75) {$d_x$};
    \node[action] (dy) at (3.2,-0.75) {$d_y$};
    \node[fact] (x) at (4.4,0.75) {$x$};
    \node[fact] (y) at (4.4,-0.75) {$y$};
    \node[action] (a) at (5.6,0.75) {$a$};
    \node[action] (b) at (5.6,-0.75) {$b$};
    \node[fact] (r) at (6.8,0) {$r$};
    \node[action] (c) at (8,0) {$c$};
    \node[fact] (g) at (9.2,0) {$g$};

    \draw[known] (u) -- (q);
    \draw[known] (v) -- (z);
    \draw[known] (q) -- (dx);
    \draw[known] (z) -- (dx);
    \draw[known] (q) -- (dy);
    \draw[known] (z) -- (dy);
    \draw[known] (dx) -- (x);
    \draw[known] (dy) -- (y);
    \draw[known] (x) -- (a);
    \draw[known] (y) -- (b);
    \draw[known] (q.north) .. controls (3.1,1.35) and (5.1,1.35) ..
      (b.north);
    \draw[known] (a) -- (r);
    \draw[possible] (b) -- (r);
    \draw[known] (r) -- (c);
    \draw[known] (c) -- (g);
  \end{tikzpicture}
  \caption{ORPG for Example~\ref{ex:running-incomplete-domain}. Circles denote
  facts and rectangles denote actions. Edge direction distinguishes
  precondition edges from add effects; the dashed edge is the possible add
  effect of $b$. Persistence edges and repeated facts are omitted.}
  \Description{A layered optimistic relaxed planning graph. Actions u and v
  produce q and z. Actions d sub x and d sub y require q and z and produce x
  and y. Action a has a known add effect r, while action b has a possible add
  effect r. Action c uses r to achieve goal g.}
  \label{fig:running-orpg}
\end{figure*}
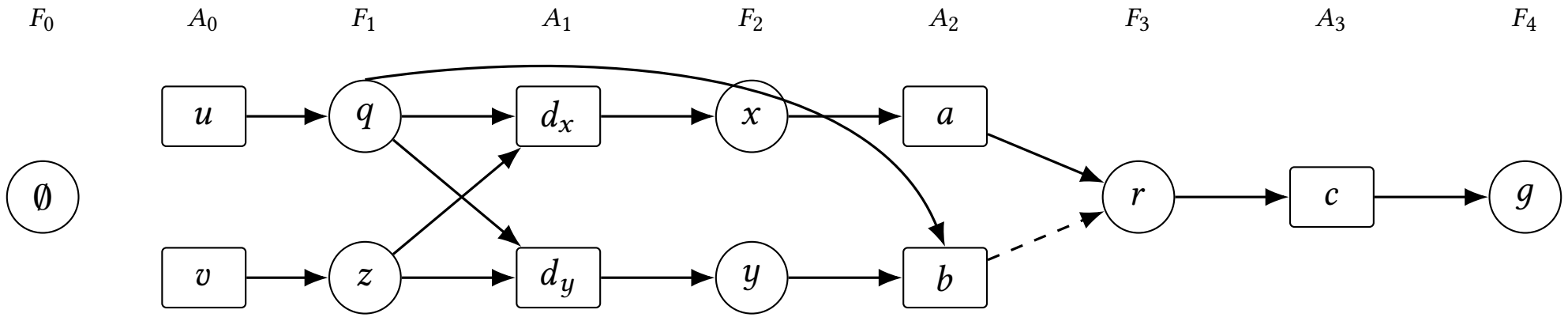

Figure~\ref{fig:running-orpg} shows the ORPG induced by
Example~\ref{ex:running-incomplete-domain}.

Landmark extraction starts from the candidate goal facts and proceeds backward through
the ORPG. For a fact $\ell$ at fact level $k$, the procedure considers every
action $a$ in action layer $k-1$ whose known or possible add effects contain
$\ell$, that is, $\ell\in\mathit{eff}^{+}(a)\cup
\widetilde{\mathit{eff}}^{+}(a)$. For each such achiever separately, its known
preconditions are proposed as landmark candidates. Each candidate then undergoes
\emph{landmark post-validation}, which keeps it only if removing its achievers
makes the goal unreachable. A candidate that passes is retained and
classified as a \emph{definite landmark} (type $D$) when it is obtained through
a known achiever for which $\ell\in\mathit{eff}^{+}(a)$, and as a \emph{possible
landmark} (type $P$) when $\ell\in\widetilde{\mathit{eff}}^{+}(a)$. 

The method also tests candidates for \emph{overlooked landmarks} (type $O$),
derived from the known preconditions and the known and possible add effects of
observed actions. Each such fact that is not already definite or possible is
accepted as overlooked if it passes the same landmark post-validation test. We write $\bar L^t(G)$ for the landmarks of type
$t\in\{D,P,O\}$ that this method extracts for a goal $G$.

In Example~\ref{ex:running-incomplete-domain}, backchaining over
Figure~\ref{fig:running-orpg} first obtains $g$ and $r$ as definite landmarks.
For $r$, its known achiever $a$ proposes $x$ as definite, whereas its possible
achiever $b$ proposes $q$ and $y$ as possible.
Post-validation rejects $x$ because the optimistic route through $b$ remains,
and rejects $y$ because the route through $a$ remains. It retains $q$, since
removing its achiever makes $g$ unreachable. The original extraction
gives $\bar L^D(G)=\{g,r\}$ and
$\bar L^P(G)=\{q\}$. The observation $d_x$ additionally exposes
$z$; it passes post-validation and is recorded as the overlooked landmark
$\bar L^O(G)=\{z\}$.

For a candidate goal $G$ and type $t$, let
$\overline{\mathit{AL}}^t(G)\subseteq\bar L^t(G)$ contain the \emph{achieved}
landmarks: those that hold in the initial state or are required or added by an
observed action. The goal-completion score is
\begin{equation}
  h_{\widetilde{\mathrm{GC}}}(G)
  =
  \frac{\sum_{t\in\{D,P,O\}} |\overline{\mathit{AL}}^t(G)|}
       {\sum_{t\in\{D,P,O\}} |\bar L^t(G)|}.
  \label{eq:incomplete-goal-completion}
\end{equation}
Goals are ranked by this score, and all highest-scoring goals are returned as
the recognized set.

\subsection{A Bayesian Perspective}
\label{sec:bayesian-landmarks}


Under an incomplete model, the observations depend on both the actor's goal
and the unknown completion in which it acts. A Bayesian view treats this
completion as a latent variable, and marginalizing it gives
\begin{equation}
  \Pr(G\mid\mathit{Obs})
  \propto
  \Pr(G)
  \sum_{C\in\mathcal C(\widetilde M)}
    \Pr(C\mid\widetilde M)\,
    \Pr(\mathit{Obs}\mid G,C).
  \label{eq:bayesian-goal-marginal}
\end{equation}
This posterior requires a likelihood $\Pr(\mathit{Obs}\mid G,C)$ for each
individual completion.

The recognizer of Pereira et al.\ avoids this requirement by summarizing all
completions with a single ORPG. It scores each goal by the fraction of its
landmarks in this graph that the observations achieve, which effectively
replaces the sum in Eq.~\eqref{eq:bayesian-goal-marginal} with one
optimistic relaxation. Its landmark types also say nothing about the
fraction of completions in which each landmark is necessary. In
Example~\ref{ex:running-incomplete-domain}, $q$ is classified as possible
because it is extracted through action $b$, whose add effect $r$ is possible,
although $q$ is a landmark in both completions.

To fill this gap, we supply a likelihood for each individual completion. Landmark-based
recognition approximates this likelihood by landmark support.
For a completion $C$, let $L_C(G)$ denote the set of fact landmarks
for $G$, and let
$\mathit{AL}_C(G)\subseteq L_C(G)$ contain the achieved landmarks. We approximate
this likelihood by the fraction of achieved landmarks,
\begin{equation}
  \Pr(\mathit{Obs}\mid G,C)
  \propto
  \frac{|\mathit{AL}_C(G)|}{|L_C(G)|}.
  \label{eq:completion-landmark-surrogate}
\end{equation}
Because we intentionally do not normalize the fraction within each completion,
Eq.~\eqref{eq:bayesian-goal-marginal} also implicitly gives more weight to
completions under which the observations achieve more landmarks, which makes
them more plausible for a goal-directed actor. 

\subsection{Per-Completion Landmarks}
\label{sec:completion-landmarks}

Eq.~\eqref{eq:completion-landmark-surrogate} needs the landmarks $L_C(G)$ of
each individual completion. Example~\ref{ex:running-incomplete-domain} has two
completions. In $C^{-}$, the possible add effect of $b$ is absent, so every plan
for $G$ uses $a$ and $L_{C^{-}}(G)=\{q,z,x,r,g\}$. In $C^{+}$, the effect is
present and $b$ provides an alternative to $a$, giving
$L_{C^{+}}(G)=\{q,z,r,g\}$. In Eq.~\eqref{eq:bayesian-goal-marginal} with the
likelihood of Eq.~\eqref{eq:completion-landmark-surrogate}, $q$ and $z$
therefore provide evidence in both completions, whereas $x$ provides evidence
only in $C^{-}$.
Per-completion landmarks also cover possible preconditions, which
the ORPG ignores. In the kitchen example, the cupboard being unlocked is a
landmark of the tea goal in the completion that requires the lock to be
released, so the observed release action supports the tea goal there.

Each completion is a complete STRIPS model, so we extract its landmarks by
standard backchaining, which starts from the facts of $G$. For each landmark not
true in $I$, it adds the preconditions shared by all of its first
achievers.\footnote{First achievers are the actions that can make the landmark
true for the first time.} This returns only
landmarks~\cite{richter2008landmarks}, so these facts need no post-validation. However, backchaining is
incomplete. In $C^{+}$, it stops at $r$, whose achievers $a$ and $b$
share no precondition, and misses $q$ and $z$. We therefore also post-validate
the facts of the observed actions with the same test as the original method,
which recovers $q$ and $z$ from the observed action $d_x$.

Together, these two steps give a sound subset of the landmarks of any single
completion and thus the approximation in
Eq.~\eqref{eq:completion-landmark-surrogate}. But evaluating
Eq.~\eqref{eq:bayesian-goal-marginal} exactly would repeat them for every
completion, whose number doubles with each annotation. We therefore propose
\emph{landmark sampling}, a recognizer that evaluates
Eq.~\eqref{eq:completion-landmark-surrogate} only on a balanced sample of
completions that satisfy the hard constraints imposed by the observations. It then sums over them with equal weight as in
Eq.~\eqref{eq:bayesian-goal-marginal}. Section~\ref{sec:method} specifies these
constraints and the sample, which PGCS shares.

\section{Planning-Based Goal Recognition in Incomplete Domains}
\label{sec:method}

The landmark likelihood of Section~\ref{sec:revise} shares a limitation with the
original score. The goal-completion score in
Eq.~\eqref{eq:incomplete-goal-completion} never decreases as observations
accumulate~\cite[Prop.~1]{pereira2020landmarkbased}, and neither does the
fraction in Eq.~\eqref{eq:completion-landmark-surrogate}. Landmarks capture
how far the observations progress toward each goal, but not how efficiently, so
a wasted step that achieves no landmark changes no score. To address
this, we replace landmark support with a plan-cost likelihood that is sensitive
to the rationality of the observed behavior.

Like the landmark likelihood, the plan-cost likelihood is evaluated on
individual completions. However, each evaluation calls a planner for every
candidate goal, so only a few dozen completions can be evaluated per problem.
Even after the forced bits of Section~\ref{sec:constraints}, the gap-free
problems in our experiments have 1,024 completions at the median and more than
a million in 16\% of them. Completions under which the observed behavior is
rational are the most likely, so these are the ones to evaluate.
\emph{Posterior-Guided Completion Search} (PGCS), summarized in
Algorithm~\ref{alg:completion-sampling}, combines the plan-cost likelihood
with a search for these completions. It first
fixes the annotations forced by hard constraints from the observations and the
candidate goals (Section~\ref{sec:constraints}). It then repeatedly samples
completions, evaluates their plan-cost likelihoods, uses the collected
evidence to guide further sampling, and aggregates the goal likelihoods over the
resulting pool into an approximate goal posterior
(Sections~\ref{sec:completion-pool-search} and~\ref{sec:posterior-guided-search}).

\begin{algorithm}[t]
\caption{Posterior-Guided Completion Search}
\label{alg:completion-sampling}
\begin{algorithmic}[1]
\Require Incomplete goal-recognition problem $\widetilde T$; proposals per
round $N_0$; maximum proposal rounds $R$; convergence tolerance
$\epsilon$; mutation rate $\rho$
\Ensure Approximate posterior $\widehat{\Pr}(G\mid\mathit{Obs})$
\State $\Phi \gets \Call{DeriveForcedBits}{\widetilde T}$
\State $\mathcal C_{\Phi} \gets
  \{C\in\mathcal C(\widetilde M) \mid C\models\Phi\}$
\State $\mathcal Q_1 \gets \Call{BalancedSample}{\mathcal C_{\Phi},N_0}$
  \Comment{feasible only}
\State $\mathcal E_0\gets\emptyset$
\For{$t=1,\ldots,R+1$}
  \ForAll{$C\in\mathcal Q_t$}
    \State $\lambda(G,C)\gets\Call{PlanLikelihood}{G,C,\mathit{Obs}}$
      for each $G\in\mathcal G$
    \State $S(C)\gets\sum_{G\in\mathcal G}\Pr(G)\,\lambda(G,C)$
  \EndFor
  \State $\mathcal E_t\gets\mathcal E_{t-1}\cup\mathcal Q_t$
  \State $\widehat{\Pr}_t\gets\Call{Aggregate}{\mathcal E_t,\lambda}$
  \If{$t=R+1$ or ($t>1$ and $\max_{G\in\mathcal G}
    |\widehat{\Pr}_t(G\mid\mathit{Obs})
     -\widehat{\Pr}_{t-1}(G\mid\mathit{Obs})|<\epsilon$)}
    \State \Return $\widehat{\Pr}_t$
  \EndIf
  \State $\boldsymbol\theta_t\gets\Call{FitContrast}{S}$
  \State $\mathcal Q_{t+1}\gets
    \Call{SampleAndMutate}{\mathcal C_{\Phi},\boldsymbol\theta_t,N_0,\rho}$
    \Comment{new, feasible only}
\EndFor
\end{algorithmic}
\end{algorithm}

\subsection{Forced-Bit Preprocessing}
\label{sec:constraints}

This subsection specifies \textsc{DeriveForcedBits} in
Algorithm~\ref{alg:completion-sampling}. We first derive
necessary conditions implied by the observations and candidate goals. These
conditions serve two purposes: they force annotation values before sampling
and reject remaining infeasible proposals before planning. For a completion
$C$, let
$\mathit{pre}_C(a)$, $\mathit{eff}_C^+(a)$, and
$\mathit{eff}_C^-(a)$ denote the projected preconditions and effects of action
$a$, and let $R_C(s)$ denote the delete-relaxed closure of state $s$. The
observation-consistency constraints depend on whether the observation sequence
has gaps. A gap-free sequence is a prefix of the actor's plan, so no action is
missing before or between observations. A gapped sequence may miss actions
anywhere in the plan.

\noindent\textbf{Gap-free observations.}
Without gaps, $\mathit{Obs}=\langle o_1,\ldots,o_m\rangle$ can be replayed
exactly from $I$. For each completion $C$, we require
\begin{equation}
  \begin{aligned}
    s_0^C &= I,\\
    \mathit{pre}_C(o_i) &\subseteq s_{i-1}^C,
      && i=1,\ldots,m,\\
    s_i^C
      &= \bigl(s_{i-1}^C\setminus\mathit{eff}_C^-(o_i)\bigr)
         \cup\mathit{eff}_C^+(o_i).
  \end{aligned}
  \label{eq:prefix-executability-constraint}
\end{equation}
This test respects action order and delete effects. It also identifies the
state $s_m^C$ reached after the observations. Since the actor must still be
able to achieve some candidate goal, we additionally require
\begin{equation}
  \exists G\in\mathcal G:\quad G\subseteq R_C(s_m^C).
  \label{eq:prefix-terminal-goal-constraint}
\end{equation}

\noindent\textbf{Gapped observations.}
When unobserved actions may occur between observations, replay is unsound,
because a missing action may establish a precondition of the next observed one.
We instead apply the necessary
conditions
\begin{equation}
  \begin{aligned}
    \mathit{pre}_C(o_i) &\subseteq R_C(I),
      && i=1,\ldots,m,\\
    \exists G\in\mathcal G &: \quad G\subseteq R_C(I).
  \end{aligned}
  \label{eq:gapped-reachability-constraints}
\end{equation}
The first condition requires every observed action to be reachable under the
completion, and the second requires at least one candidate goal to be reachable
from the initial state. Both are necessary but not sufficient for observation
consistency and goal achievability, so they may admit infeasible completions.

\noindent\textbf{From hard constraints to forced bits.}
The constraints above characterize complete assignments, but enumerating all
assignments that satisfy them would defeat the purpose of sampling. As a
preprocessing step, we use these constraints to fix annotation bits. Let
$x_j\in\{0,1\}$ encode whether possible annotation $j$ is realized, and let
$F_1$ and $F_0$ contain the indices fixed to one and zero, respectively. We
derive these sets using \emph{failed-literal probing}, a standard
preprocessing technique in SAT solving~\cite{lynce2003probing}, and write $\Phi$ for
the current partial assignment. For each bit not yet fixed by $\Phi$, we temporarily assign its
less permissive value and test whether the relevant executability or
reachability condition can still hold. All other unfixed annotations are
treated optimistically during this test: possible add effects are enabled,
whereas possible preconditions and delete effects are disabled. We repeat this process
until a complete pass forces no additional bits.

After the preprocessing, the forced bits define the partial assignment and reduced
completion space
\begin{equation}
  \Phi
  =
  \bigwedge_{j\in F_1} x_j
  \;\land\!
  \bigwedge_{j\in F_0} \neg x_j,
  \qquad
  \mathcal C_\Phi
  =
  \{C\in\mathcal C(\widetilde M)\mid C\models\Phi\}.
  \label{eq:forced-annotation-constraints}
\end{equation}
Only annotations not fixed by $\Phi$ will be sampled in the subsequent sampling process.

\begin{example}[Forced annotation]
\label{ex:forced-annotation}
Suppose $p\notin I$, an observed action requires $p$, and a possible add effect
encoded by $x_j$ is the only way to establish it. Probing $x_j=0$ makes the
observation infeasible even when all other annotations are interpreted
optimistically, so preprocessing forces $x_j=1$.
\end{example}

Forcing never removes a feasible completion. Because STRIPS preconditions and
goals are positive, a completion with fewer preconditions and delete effects and
more add effects satisfies every hard constraint that a less permissive one
satisfies. A probe tests the most permissive completion that agrees with $\Phi$
and gives bit $j$ its less permissive value. If this completion fails, so does
every completion that agrees with $\Phi$ and gives $j$ this value, and fixing
$j$ to its other value keeps every feasible completion.

Each forced bit halves the nominal completion space, so $\mathcal C_\Phi$
contains $2^{K-|F_0|-|F_1|}$ completions. Constraints that
fix no single bit, such as $x_1\lor x_2$, remain implicit, because deriving
them in general could be as hard as enumerating the feasible completions. They
are checked for each proposal before planning, so PGCS evaluates only feasible
completions (Algorithm~\ref{alg:completion-sampling}).

\subsection{Iterative Completion-Pool Search}
\label{sec:completion-pool-search}

After forced-bit preprocessing, PGCS iteratively builds the pool of completions over
which the goal posterior is aggregated. The pool determines how well this
posterior is approximated, so it should aim to cover the completions that
explain the observations well.

Let $K_\Phi=K-|F_0|-|F_1|$ be the number of free annotations. Independent
random draws may overrepresent particular bit values or combinations when the
sample budget is small. \textsc{BalancedSample} instead initializes $\mathcal Q_1$ from a randomized strength-two
orthogonal design: every free bit is on and off equally often, and
the four assignments $(0,0)$, $(0,1)$, $(1,0)$, and $(1,1)$ occur equally often
for every pair of bits. This provides systematic pairwise coverage with a number of completions
that grows linearly with $K_\Phi$. PGCS keeps up to $N_0$ rows of this design
that satisfy the hard constraints.

Within each round, \textsc{PlanLikelihood} evaluates a feasible completion
against every candidate goal. Following probabilistic plan recognition as
planning~\cite{ramirez2010probabilistic} in the cost-difference form of Masters
and Sardina~\cite{masters2017cost}, let $\mathit{cost}^*(G,C)$ be the
cost of an optimal plan for $G$ under $C$, and let
$\mathit{cost}^*_{\mathit{Obs}}(G,C)$ be the cost of an optimal plan that is
also consistent with the observations. We define
\begin{equation}
  \begin{aligned}
    \Delta(G,C)
      &= \mathit{cost}^*_{\mathit{Obs}}(G,C)-\mathit{cost}^*(G,C),\\
    \lambda(G,C)
      &= \exp\!\left(-\beta\Delta(G,C)\right),
  \end{aligned}
  \label{eq:plan-cost-likelihood}
\end{equation}
where $\beta>0$ controls sensitivity to deviations from optimal behavior. If no
observation-consistent plan exists, we set $\lambda(G,C)=0$. A zero cost difference
means that the observations are compatible with an optimal plan to $G$; larger
differences provide evidence against $G$. For a bounded-rational actor that follows each plan $\pi$ with probability
proportional to $e^{-\beta\,\mathit{cost}(\pi)}$, $\Pr(\mathit{Obs}\mid G,C)$ is
the share of this probability on plans consistent with the observations.
Keeping only the cheapest plan in both the numerator and the denominator of this
share gives $\lambda(G,C)$.

Landmark sampling (Section~\ref{sec:completion-landmarks}) evaluates
Eq.~\eqref{eq:completion-landmark-surrogate} on every row of the same orthogonal
design that satisfies the hard constraints.

\subsection{Posterior-Guided Update}
\label{sec:posterior-guided-search}

After evaluating $\mathcal Q_t$ using Eq.~\eqref{eq:plan-cost-likelihood},
PGCS assigns each completion the marginal evidence 
\begin{equation}
  S(C)=\sum_{G\in\mathcal G}\Pr(G)\,\lambda(G,C).
  \label{eq:completion-evidence}
\end{equation}
A completion receives a high score when it supports an efficient explanation
of the observations for at least one candidate goal. \textsc{Aggregate}
computes the current goal belief by summing each goal's likelihood over the
pool $\mathcal E_t$,
\begin{equation}
  \widehat{\Pr}_t(G\mid\mathit{Obs})
  =
  \frac{\displaystyle\Pr(G)\sum_{C\in\mathcal E_t}\Pr(C\mid\widetilde M)\,
         \lambda(G,C)}
       {\displaystyle\sum_{C\in\mathcal E_t}\Pr(C\mid\widetilde M)\,S(C)}.
  \label{eq:pool-goal-belief}
\end{equation}
As in Eq.~\eqref{eq:bayesian-goal-marginal}, this belief is the goal marginal
of the joint posterior
$\Pr(G,C\mid\mathit{Obs})\propto\Pr(G)\Pr(C\mid\widetilde M)\lambda(G,C)$, with
the sum over completions restricted to the pool, which makes it robust to poor
completions in the pool. Summing the joint posterior over goals gives the
completion posterior $\Pr(C\mid\mathit{Obs})\propto\Pr(C\mid\widetilde M)S(C)$,
and the belief averages the goal posteriors $\Pr(G\mid\mathit{Obs},C)$ of the
individual completions under it. A completion that explains the observations
poorly has a small $S(C)$, so its goal posterior barely affects the belief.

\textsc{FitContrast} compares the posterior weight $\omega(C)=\Pr(C\mid\widetilde
M)\,S(C)$ obtained when each free annotation is on and off across all
completions seen so far. Rejected completions are included with weight zero.
For annotation $j$, we set
\begin{equation}
  \theta_{t,j}
  =
  \frac{\operatorname{mean}\{\omega(C)\mid x_j(C)=1\}}
       {\displaystyle
        \sum_{v\in\{0,1\}}
        \operatorname{mean}\{\omega(C)\mid x_j(C)=v\}}.
  \label{eq:contrast-bit-bias}
\end{equation}
This ratio measures whether completions containing the annotation are more
plausible a posteriori than those omitting it. \textsc{SampleAndMutate} draws
each free bit with this probability and flips it with
probability $\rho$ to keep exploring,
giving the effective inclusion probability
$\bar\theta_{t,j}=\rho+(1-2\rho)\theta_{t,j}$. This update follows
estimation-of-distribution algorithms such as PBIL~\cite{baluja1994population}
and the cross-entropy method~\cite{rubinstein1999cross}, with the posterior
weight of a completion in place of a fitness value.

The next round evaluates the proposals drawn from these biased bits. PGCS
stops after $R$ rounds
or once the belief has converged,
\begin{equation}
  \max_{G\in\mathcal G}
  \left|
    \widehat{\Pr}_t(G\mid\mathit{Obs})
    -
    \widehat{\Pr}_{t-1}(G\mid\mathit{Obs})
  \right|
  <\epsilon.
  \label{eq:pgcs-convergence}
\end{equation}
PGCS returns the belief of the final round as its
approximate goal posterior. 

\section{Experiments}
\label{sec:experiments}

We use two benchmarks that differ in which actions are missing from the
observations. The \emph{gapped} benchmark is that of Pereira et
al.~\cite{pereira2018goalrecognition,pereira2019landmarkenhanced}. It covers 15
domains, whose models were made
incomplete by turning 20, 40, 60 or 80\% of the known preconditions and effects
into possible ones and adding further possible preconditions and effects, with
three random incomplete models per level. Each observation sequence is a
subsequence of a plan for the intended goal that keeps 10, 30, 50 or 70\% of
its actions, giving 69,264 problems. We build the \emph{gap-free} benchmark from the full observation sequences of
the same problems by keeping their first 20, 40, 60 or 80\% of actions, which
gives 25,968 problems. As a result, every problem has an incompleteness level and an
observability level. 

All recognizers return every highest-scoring goal. We report accuracy, the
fraction of problems in which the intended goal is among the recognized goals,
and spread, the average number of recognized
goals~\cite{pereira2020landmarkbased}. As in previous
work~\cite{pereira2019landmarkenhanced}, our main metric is the F1-score, which
over a set of problems is
$\mathrm{F1}=2\,\mathit{accuracy}/(1+\mathit{spread})$. We test differences
with two-sided paired permutation tests over problems (10,000 permutations).
Each problem runs on a single core with a 600\,s time budget.

We compare three recognizers. \emph{Original} is our reimplementation of
$h_{\widetilde{\mathrm{GC}}}$ by Pereira et
al.~\cite{pereira2019landmarkenhanced}. \emph{Landmark sampling} averages the landmark
likelihood of Eq.~\eqref{eq:completion-landmark-surrogate} over the completions
of the orthogonal design that satisfy the hard constraints, as described in
Section~\ref{sec:completion-landmarks}. \emph{PGCS} runs
Algorithm~\ref{alg:completion-sampling} with $\beta=1$, $N_0=16$, $R=10$,
$\rho=0.15$ and $\epsilon=0.01$. It approximates the optimal costs in
Eq.~\eqref{eq:plan-cost-likelihood} with Fast
Downward~\cite{helmert2006fast}, using lazy greedy search with the FF
heuristic~\cite{hoffmann2001ff} and preferred operators. Each planner call is
limited to 1\,s.
For gap-free observations, the observation-consistent cost replays the
observations and plans from the resulting state. For gapped observations, the
observations are compiled into the task following the approach of Ram\'{\i}rez and
Geffner~\cite{ramirez2009plan}. For more implementation details and edge case handling, see the supplementary material.

\subsection{Recognition Performance}
\label{sec:recognition-results}

\begin{figure}[t]
  \centering
  \includegraphics[width=\columnwidth]{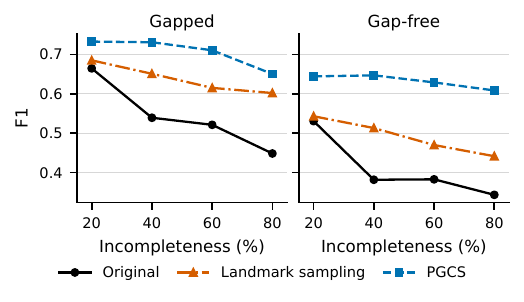}
  \caption{F1 by incompleteness level.}
  \Description{Two line plots of F1 against the incompleteness level of the
  domain model (20 to 80 percent), one for the gapped and one for the gap-free
  benchmark, each with the original method, landmark sampling and PGCS. The
  original drops steeply as incompleteness grows, landmark sampling drops less,
  and PGCS drops least and stays highest at every level on both benchmarks.}
  \label{fig:main-f1}
\end{figure}

\begin{figure}[t]
  \centering
  \includegraphics[width=\columnwidth]{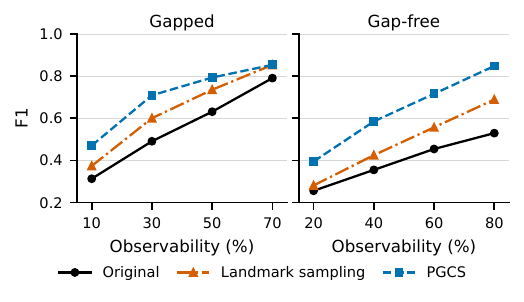}
  \caption{F1 by observability level.}
  \Description{Two line plots of F1 against observability, one for the gapped
  benchmark (10 to 70 percent) and one for the gap-free benchmark (20 to 80
  percent), each with the original method, landmark sampling and PGCS. F1 rises
  with observability for all three. On the gap-free benchmark, PGCS is highest
  at every level. On the gapped benchmark, PGCS is highest from 10 to 50
  percent and equal to landmark sampling at 70 percent. Landmark sampling lies
  above the original at every level on both benchmarks.}
  \label{fig:main-f1-obs}
\end{figure}

Figure~\ref{fig:main-f1} shows F1 by incompleteness level on the problems that
all three recognizers solve. The original degrades sharply as the model
becomes more incomplete, from 0.664 to 0.448 with gaps and from 0.530 to 0.343
without, whereas PGCS degrades least, from 0.732 to 0.650 and from 0.644 to
0.608, so its advantage is larger for more incomplete models ($p<0.001$ at
every level).
Across observability levels (Figure~\ref{fig:main-f1-obs}), PGCS achieves the
highest F1 at every gap-free
level and from 10 to 50\% observability with gaps ($p<0.001$), and ties with
landmark sampling at 70\%, where both reach 0.853. Landmark sampling improves
on the original at every observability and incompleteness level of both
benchmarks ($p<0.01$).

\begin{table}[t]
  \caption{F1 per domain pooled over observability levels, and mean time per
  problem in seconds, on 57,118 gapped and 23,676 gap-free problems (LS:
  landmark sampling).}
  \label{tab:main-domains}
  \small
  \setlength{\tabcolsep}{4pt}
  \begin{tabular}{@{}lcccccc@{}}
    \toprule
    & \multicolumn{3}{c}{Gapped} & \multicolumn{3}{c}{Gap-free} \\
    \cmidrule(lr){2-4}\cmidrule(l){5-7}
    Domain & Original & LS & PGCS & Original & LS & PGCS \\
    \midrule
    Blocksworld       & .530 & .500 & \textbf{.578} & .356 & .350 & \textbf{.445} \\
    Campus            & .797 & .761 & \textbf{.828} & .832 & \textbf{.835} & .732 \\
    Depots            & .650 & \textbf{.659} & .606 & .448 & .512 & \textbf{.561} \\
    Driverlog         & .668 & .616 & \textbf{.771} & .630 & .577 & \textbf{.692} \\
    DWR               & .654 & \textbf{.704} & .516 & .503 & \textbf{.526} & .486 \\
    Easy-IPC-Grid     & .406 & .644 & \textbf{.833} & .228 & .270 & \textbf{.543} \\
    Ferry             & .806 & \textbf{.827} & .765 & .806 & .815 & \textbf{.843} \\
    Intrusion-Det.    & .433 & .538 & \textbf{.691} & .464 & .454 & \textbf{.701} \\
    Kitchen           & .488 & .444 & \textbf{.659} & .477 & .426 & \textbf{.738} \\
    Logistics         & .436 & .654 & \textbf{.771} & .230 & .371 & \textbf{.645} \\
    Miconic           & .689 & \textbf{.838} & .753 & .648 & .788 & \textbf{.798} \\
    Rovers            & .613 & .666 & \textbf{.756} & .723 & .757 & \textbf{.876} \\
    Satellite         & .669 & .682 & \textbf{.732} & .649 & .671 & \textbf{.693} \\
    Sokoban           & .512 & .592 & \textbf{.680} & .432 & .498 & \textbf{.617} \\
    Zeno-Travel       & .736 & .760 & \textbf{.843} & .680 & .706 & \textbf{.845} \\
    \midrule
    All               & .534 & .639 & \textbf{.706} & .397 & .491 & \textbf{.632} \\
    \midrule
    Time (s)          & 1.2 & 7.6 & 126.0 & 1.3 & 8.6 & 70.6 \\
    \bottomrule
  \end{tabular}
\end{table}

Table~\ref{tab:main-domains} breaks F1 down by domain on the same problems that
all three recognizers solve. Landmark sampling
improves on the original in 11 of the 15 domains on each benchmark. PGCS has the highest F1
in 11 of the 15 gapped and 13 of the 15 gap-free domains. On the gapped
benchmark, landmark sampling outperforms it in \textsc{Depots}, \textsc{DWR},
\textsc{Ferry} and \textsc{Miconic}, mainly because planner calls run out of
time. In
\textsc{DWR} at 70\% observability, 26\% of the calls fail, and PGCS recognizes all candidate
goals in 19\% of the problems.
On the gap-free benchmark, landmark sampling outperforms PGCS only in
\textsc{Campus}, and \textsc{DWR} by a small margin. In \textsc{Campus}, the observations
do not follow rational plans. Under the true completion, the
observed prefix is part of an optimal plan for the intended goal in none of the
540 \textsc{Campus} problems at 40 to 80\% observability, so the plan-cost
likelihood penalizes the intended goal, which is a known difficulty for cost-based
recognition of irrational agents~\cite{masters2019goal}.

Landmark sampling is far cheaper than PGCS because it calls no planner. On the
gapped benchmark, it takes 7.6\,s per problem on average and less than 0.6\,s
on half of the problems, against 126\,s for PGCS on the problems that all three
solve (Table~\ref{tab:main-domains}, last row). Like the original, it also
solves at least 99.8\% of the problems within the 600\,s limit, whereas PGCS
solves 79--89\% of the gapped and 83--96\% of the gap-free problems, more as
observability grows. If each problem that
PGCS does not solve counts as recognizing every candidate goal, PGCS still
achieves the highest F1 at every observability and incompleteness level of the
gap-free benchmark, 0.518 on all problems against 0.485 for landmark sampling
and 0.398 for the original. On the gapped benchmark, it then falls to 0.474,
below landmark sampling at every such level and below the original's 0.540.
We also test a hybrid approach, with landmark sampling answering
whenever PGCS does not finish. On all problems, this hybrid achieves the
highest F1 at every observability and incompleteness level of both benchmarks,
and an F1 of 0.691 with gaps and
0.613 without, against 0.636 and 0.485 for landmark sampling. The supplementary
material reports the results on all problems and of the hybrid in detail.

\subsection{Ablation of Landmark Sampling}
\label{sec:landmark-ablation}

Landmark sampling differs from the original in three ways. It determines
landmarks by their necessity in individual completions, evaluates them on
sampled completions instead of a single ORPG, and applies the hard constraints.
To find which of these accounts for its improvement, we add them one at a time
on the gapped benchmark. \emph{Revised semantics} keeps the single ORPG but
approximates from it which facts are landmarks in every completion and which
only in some, and scores goals with $h_{\widetilde{\mathrm{GC}}}$.
\emph{+\,Sampling} evaluates the
landmark likelihood on the sampled completions, and \emph{+\,Hard constraints} also fixes the forced bits before
sampling and rules out goals that a completion makes unreachable
(Section~\ref{sec:constraints}), which is the full landmark sampling method reported in Section~\ref{sec:recognition-results}.

\begin{figure}[t]
  \centering
  \includegraphics[width=\columnwidth]{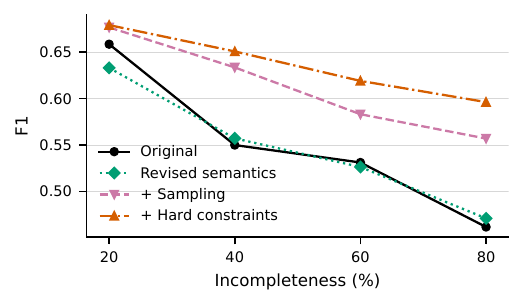}
  \caption{F1 of the landmark-based ablation by incompleteness level on
  gapped problems.}
  \Description{A line plot of F1 against the incompleteness level of the domain
  model (20, 40, 60 and 80 percent) for the original method and three variants
  that add the revised semantics, sampling and the hard constraints in turn. The
  revised semantics stays close to the original. Adding sampling raises F1 at
  every level, increasingly with incompleteness, and adding the hard constraints
  raises it further from 40 percent on.}
  \label{fig:landmark-gapped}
\end{figure}

Figure~\ref{fig:landmark-gapped} shows that the revised semantics alone leaves
F1 unchanged overall (0.540 for both).
With equal counts,
Eq.~\eqref{eq:incomplete-goal-completion} ignores the landmark types, so the
revised semantics only changes which facts count as landmarks. 
Sampling accounts for most of the improvement, with gains of 0.044 at 20\%
incompleteness and 0.057 to 0.086 at the higher levels ($p<0.001$). It
weights each landmark by the completions in which it is necessary and accounts
for possible preconditions, which separates goals that a single relaxation
scores equally. The hard constraints raise F1 by a further 0.017 to 0.039 from
40\% incompleteness on ($p<0.001$), but not significantly at 20\%, where the
models are least incomplete. Both sampling and the hard constraints thus
contribute to the improvement of landmark sampling over the original.

\subsection{Ablation of PGCS}
\label{sec:proposal-ablation}

PGCS differs from landmark sampling in its likelihood and in its search. We
isolate the two on the gap-free benchmark with three baselines that use the
plan-cost likelihood on completions.
\emph{Optimistic} evaluates only the completion that the ORPG of the original
method stands for. \emph{Uniform} draws completions uniformly after fixing the
forced bits, and
\emph{Orthogonal} evaluates every row of the design once without the following
iterations. We compare them on the 23,590 gap-free problems that all four
solve. We measure the quality of the
pool in two ways. \emph{Agreement} is the mean fraction of possible
preconditions and add effects on which a completion in the pool matches $C^*$, and
\emph{$C^*$ evaluated} is the fraction of problems whose final pool contains
$C^*$.

\begin{table}[t]
  \caption{Completion proposals on gap-free problems.}
  \label{tab:proposals}
  \small
  \begin{tabular}{@{}lccc@{}}
    \toprule
    Proposal & F1 & Agreement & $C^*$ evaluated \\
    \midrule
    Optimistic   & .418 & .378 & 0.0\% \\
    Uniform      & .594 & .582 & 16.4\% \\
    Orthogonal   & .603 & .583 & 16.8\% \\
    PGCS         & \textbf{.632} & \textbf{.624} & \textbf{33.8\%} \\
    \bottomrule
  \end{tabular}
\end{table}

The three baselines share the plan-cost likelihood. Orthogonal achieves the
highest F1 among them, 0.603 against 0.418 for Optimistic and 0.594 for Uniform
($p<0.001$), so evaluating many completions matters, and the balanced design
helps further.
Orthogonal evaluates completions from the same orthogonal design as landmark
sampling, so comparing the two isolates the likelihood. On the problems of
Table~\ref{tab:proposals}, replacing the landmark likelihood by the plan-cost
likelihood raises F1 from 0.490 to 0.603 ($p<0.001$). The plan-cost likelihood
recognizes about as many goals (spread 1.32 against 1.29) but keeps the intended
goal far more often (accuracy 69.9 against 56.2\%). This shows that the plan-cost likelihood is more discriminative than the
landmark likelihood and accounts for most of the improvement of PGCS over
landmark sampling.

\begin{figure}[t]
  \centering
  \includegraphics{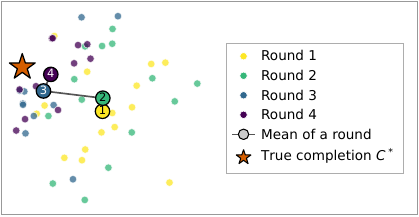}
  \caption{Completions evaluated by PGCS on a gap-free \textsc{Logistics} problem
  at 40\% observability, embedded in the plane by multidimensional scaling of
  their Hamming distances.}
  \Description{A scatter plot of completions in an unlabelled plane, colored by
  PGCS round from 1 to 4, with the true completion as an orange star on the
  left. The round-1 completions spread over the right half. The means of the
  rounds, drawn as large numbered circles joined by a line, move left towards
  the star, and the means of rounds 3 and 4 lie next to it.}
  \label{fig:pgcs-embedding}
\end{figure}

The search also adds a small gain.
Table~\ref{tab:proposals} shows that PGCS achieves a higher F1 than Uniform
and Orthogonal, 0.632 against 0.594 and 0.603
($p<0.001$). Its pool is also of higher quality. Its agreement with
$C^*$ is 0.624 against 0.582 and 0.583, and it evaluates $C^*$ in 34\% of the
problems against 16 and 17\%. Figure~\ref{fig:pgcs-embedding} shows how the
search approaches $C^*$ on one problem. Across 127 sampled problems that run at
least four rounds, the mean fraction of annotations on which the proposed
completions differ from $C^*$ falls from 0.437 in the first round to 0.358 in
the fourth, against 0.442 for a random completion. Because PGCS evaluates more
than three times as many completions as the baselines, we also compare it with
Uniform at a similar completion budget. On the 23,348 gap-free problems
that both solve, PGCS still achieves a
higher F1 (0.633 against 0.623, $p<0.001$), and its pool agrees better with
$C^*$ (0.624 against 0.583, $p<0.001$), with details in the supplementary
material. The search thus adds a better pool of completions, which further improves the
goal posterior.

\section{Related Work}
\label{sec:related}

Goal recognition has been approached with plan
libraries~\cite{kautz1986generalized,geib2009probabilistic} and with domain
models~\cite{ramirez2009plan,ramirez2010probabilistic, pereira2020landmarkbased}. In these approaches, the observer is assumed to know the actor's
model. Early work relaxed this assumption for plan libraries by completing an
incomplete library from observed behavior~\cite{lee1998partial} or
by planning~\cite{kerkez2002case}. More recently, Zhuo~\cite{zhuo2019recognizing}
recognizes multi-agent plans when both team plans and action models are
incomplete. Closest to our setting, Pereira et
al.~\cite{pereira2018goalrecognition,pereira2019landmarkenhanced} recognize
goals in incomplete STRIPS domains from the landmarks of a single optimistic
relaxed planning graph.

On the other hand, action-model
learning~\cite{yang2007learning,cresswell2013acquiring,aineto2019learning,juba2021safe,jansen2025learning,gosgens2026learning}
treats observations as evidence about the domain model. Among these methods, Zhuo et
al.~\cite{zhuo2013refining} are the most related, refining a partially specified domain
model whose actions omit some preconditions and effects with MAX-SAT
constraints derived
from the executability of correct plan traces. Instead of learning a model,
Aineto et al.~\cite{aineto2019model} choose among a finite set of candidate
models, scoring each by how many edits it needs before the observations can
reach a known goal. All these methods aim to identify one model, and none
uses rationality as evidence. For example, the
score of Aineto et al. measures only consistency, so both kitchen completions receive the same score.

Rather than identifying one model, planning with incomplete domain models keeps
the uncertainty. It seeks plans that remain valid across
completions~\cite{garland2002plan,weber2011planning,nguyen2013synthesizing,nguyen2017robust}
and measures a plan's robustness by marginalizing over completions~\cite{weber2011planning,nguyen2013synthesizing}. Theory-of-mind models
likewise marginalize over an agent's beliefs~\cite{baker2017rational} or
planning process~\cite{zhixuan2020online} to infer its goals. Inverse
reinforcement learning goes further and estimates an agent's dynamics jointly
with its reward~\cite{herman2016inverse}, or its beliefs about the dynamics
from tasks with known rewards~\cite{reddy2018where}, but both learn from
multiple demonstrations with observed states. Our formulation differs from all
of these lines of work by treating the completion of an incomplete STRIPS
domain as a latent variable of goal recognition, so that a single observation
sequence both prunes and weights the completions. 

\section{Conclusion}
\label{sec:conclusion}

We took a Bayesian view of goal recognition in incomplete domains that treats
the completion as a latent variable. The observations then both rule out
completions and weight the remaining ones by how rationally they explain the
observed behavior. Under this view, both recognizers improve on the established method by a margin that is
larger for more incomplete domain models. Landmark sampling
is the efficient choice,
whereas PGCS achieves the highest F1 when the time budget allows. A practical
system can combine the two, answering with landmark sampling within seconds and
refining the answer with PGCS when planning finishes, and in our experiments
this combination achieves the highest F1 on all problems. The search of PGCS
also finds completions closer to the actor's true model than unguided
proposals, so the observations inform both the recognized goal
and the inferred model. 

Like most goal recognition approaches, our recognizers
assume noise-free observations and uniform priors over goals and completions,
and PGCS further assumes a near-rational actor. In future work, we plan to relax
these assumptions and to integrate the recognizers into multi-agent systems, where an agent could jointly refine
its own model of a shared environment and recognize the goals of others.

\bibliographystyle{ACM-Reference-Format} 
\nocite{pereira2019landmarkenhanced}

\bibliography{sample}


\end{document}